\documentclass[sigconf]{acmart}

\usepackage{algorithm}
\usepackage{algpseudocode} 
\AtBeginDocument{%
  }

\setcopyright{acmlicensed}
\copyrightyear{2018}
\acmYear{2018}
\acmDOI{XXXXXXX.XXXXXXX}
\acmConference[Conference acronym 'XX]{Make sure to enter the correct
  conference title from your rights confirmation email}{June 03--05,
  2018}{Woodstock, NY}
\acmISBN{978-1-4503-XXXX-X/2018/06}

\begin{document}

\title{From Stable Semantics to Fine-grained Signals: Hierarchical Semantic Residual Learning for Scalable, Robust and Predictable Recommendation}


\author{Yue Zhang}
\email{joycez@meta.com}
\authornotemark[1]
\affiliation{%
  \institution{Meta Platform Inc.}
  \city{Menlo Park}
  \state{CA}
  \country{USA}
}

\author{Jingyi Guan}
\email{jingyiguan@meta.com}
\affiliation{%
  \institution{Meta Platform Inc.}
  \city{Menlo Park}
  \state{CA}
  \country{USA}
}

\author{Fei Jia}
\email{fjia@meta.com}
\affiliation{%
  \institution{Meta Platform Inc.}
  \city{Bellevue}
  \state{WA}
  \country{USA}
}

\author{Hangjun Xu}
\email{hangjunxu@meta.com}
\affiliation{%
  \institution{Meta Platform Inc.}
  \city{Menlo Park}
  \state{CA}
  \country{USA}
}

\author{Yucheng Liu}
\email{yuchengliu@meta.com}
\affiliation{%
  \institution{Meta Platform Inc.}
  \city{Menlo Park}
  \state{CA}
  \country{USA}
}

\author{Vinodh Kumar Sunkara}
\email{vinodhsunkara@meta.com}
\affiliation{%
  \institution{Meta Platform Inc.}
  \city{Menlo Park}
  \state{CA}
  \country{USA}
}

\author{Parsa Saadatpanah}
\email{parsasp@meta.com}
\affiliation{%
  \institution{Meta Platform Inc.}
  \city{Menlo Park}
  \state{CA}
  \country{USA}
}

\author{Vijay Pappu}
\email{psnvijay@meta.com}
\affiliation{%
  \institution{Meta Platform Inc.}
  \city{New York}
  \state{NY}
  \country{USA}
}


\renewcommand{\shortauthors}{Zhang et al.}

\begin{abstract}
Industrial-scale recommendation systems commonly employ multi-stage ranking architectures, progressing from coarse retrieval to fine-grained scoring. However, as the candidate corpus expands, driven by automated creation and generative content, these systems face three compounding challenges: (1) Scalability, where candidate growth outpaces compute and latency budgets, forcing aggressive early-stage truncation that reduces ranking coverage and limits the marginal value of increased candidate diversity; (2) Sparsity, where growing cardinality fragments per-entity supervision, amplifying variance and weakening cold-start and long-tail generalization; and (3) Predictability, where the lack of explicit control over how heterogeneous signals are consumed can cause minor input or configuration perturbations to trigger disproportionate shifts in prediction and delivery outcomes, undermining system stability and user experience. In this paper, we propose Hierarchical Semantic Residual Learning (HSRL), a hierarchical semantic paradigm that systematically allocates model capacity across coarse-to-fine semantic tiers. Coarse tiers operate on stable semantic units with shared computation and aggregated supervision, producing robust and stable baseline predictions, while finer tiers apply lightweight residual refinements under explicit regularization to capture granularity and distinctions while bounding their influence on overall predictions. We tested HSRL in Meta's recommender system at retrieval and ranking stages, demonstrating significant gain across offline and online A/B experiments, together with enhanced scalability, stability and predictability under incremental updates. Although evaluated in the ads stack, HSRL is a general framework and can be applied broadly to large-scale recommendation and retrieval systems facing similar scaling, sparsity, and stability challenges.

\end{abstract}




\received{20 February 2007}
\received[revised]{12 March 2009}
\received[accepted]{5 June 2009}

\maketitle

\section{Introduction}

In modern recommender systems, handling extremely high volume of items has been a long-standing challenge for retrieval. Embedding-based Retrieval \cite{huang2020embedding} has been a typical choice for this problem, as it helps address the computational demands of deep neural networks, which usually adopt architectures such as the two-tower model (also known as the Siamese/dual-encoder architectures \cite{bromley1993signature}).  

\begin{center}
\textbf{Limitations of The Two-Tower Retrieval System}
\end{center}

The two-tower model is known to be efficient as item embeddings can be pre-computed, and the online computation of user/query embeddings can be amortized across all the items in the same request. As large language models become increasingly popular, there have also been efforts to make the two-tower paradigm more powerful leveraging transformer model architectures (e.g.,  GTR \cite{ni2022large}, ColBERT \cite{khattab2020colbert}).

Despite the computational efficiency, the performance of two-tower architectures often struggle to scale gracefully as the candidate corpus grows: the representation space explodes while per-entity feedback becomes sparse, leading to higher variance and unstable long-tail behavior. At the same time, model scaling (e.g., DCN \cite{wang2017deep}, DHEN \cite{zhang2022dhen}) is increasingly constrained by online latency and serving cost, making it difficult to solve this problem with richer interactions or higher model complexity in general. 

These issues are further exacerbated if the embedding quality becomes low. Most embeddings have been mapped from raw (user/item) IDs, often ephemeral, and derived features on top, and were then further processed by deep learning networks (e.g., DLRM \cite{covington2016deep}). However, several data-related trends have emerged that have significantly challenged the traditional way of learning item embedding representations. In particular, (1) item cardinality: the significant growth of the item corpus (often in the $O(1B)$ range) has led to sub-optimal hash collisions during embedding look up; (2) ID drifting: the majority of items may enter and leave the system within short time periods \cite{gama2014survey}, which can cause unexpected volatility in representation learning; (3) sparse per item feedback: sparser per item supervision makes it more challenging to make the model stable and generalizable.

\begin{center}
\textbf{Key Innovation: Hierarchical Semantic Residual Learning (HSRL)}
\end{center}

Motivated by these challenges, we propose \textbf{HSRL}, a \textbf{H}ierarchical \textbf{S}emantic \textbf{R}esidual \textbf{L}earning framework that organizes items into \emph{coarse-to-fine semantic tiers} and learns predictions via \emph{incremental residual refinement}: a coarse tier provides a stable semantic anchor, and residual tiers add lightweight corrections to model fine-grained interactions. With \emph{tier-aware signal regularization} that controls where high-variance signals can influence the prediction, HSRL improves model stability and predictability (made precise in Section \ref{ref: hsrl})  without sacrificing personalization. We further introduce semantic clustering for compute sharing at coarse tiers, enabling higher-capacity modeling under strict latency budgets. This design supports scalable capacity allocation, robust long-tail learning, and more predictable delivery behavior in large-scale ranking systems.

HSRL is a very compelling retrieval paradigm among some of the classic retrieval paradigms mentioned above including state-of-the-art generative retrieval paradigms. Table~\ref{tab:paradigm_compare} provides a high-level conceptual positioning of representative retrieval paradigms along commonly discussed system dimensions. It serves as a conceptual comparison to demonstrate the design objectives of the various paradigms, rather than a quantitative head-to-head benchmark.

For quantitative evaluations, we evaluate HSRL against the strongest non-HSRL baseline under the same serving setting and deployment constraints as discussed in Section~\ref{benchmark}. This also allows us to isolate the value of HSRL’s key design choices under fixed infra constraints such as latency and compute budget. A broader cross-paradigm comparison would be valuable, but such a comparison would require a common serving and evaluation setup to make compute/latency budgets meaningfully comparable, which is beyond the scope of this submission and is part of an ongoing work.

\begin{table*}[tb]
  \caption{Qualitative Comparison of Retrieval Paradigms}
  \label{tab:paradigm_compare}
  \centering
  \small
  \setlength{\tabcolsep}{5pt}
  \newcommand{\RowH}{5.5ex} 
  \newcommand{\cell}[1]{\parbox[c][\RowH][c]{\linewidth}{\raggedright #1}}

  \begin{tabular}{p{0.12\textwidth} p{0.18\textwidth} p{0.18\textwidth} p{0.18\textwidth} p{0.20\textwidth}}
    \toprule
    \cell{\textbf{Feature}} &
    \cell{\textbf{Two-Tower (Dense Retrieval)}} &
    \cell{\textbf{DLRM (Fine Ranking)}} &
    \cell{\textbf{Generative Retrieval (TIGER \cite{rajput2023recommender})}} &
    \cell{\textbf{HSRL (This Paper)}} \tabularnewline
    \midrule

    \cell{Representation} &
    \cell{ID-based item dense embeddings} &
    \cell{ID-based $\langle$User, Item$\rangle$ interaction} &
    \cell{Semantic ID} &
    \cell{Semantic clusters + residuals} \tabularnewline

    \cell{Model Quality} &
    \cell{Low} &
    \cell{High} &
    \cell{Medium--High} &
    \cell{Medium--High} \tabularnewline

    \cell{Inference Cost} &
    \cell{Low (pre-compute, ANN)} &
    \cell{High (for large-scale retrieval)} &
    \cell{High (beam search)} &
    \cell{Low--Medium (hybrid CPU/GPU)} \tabularnewline

    \cell{Cold Start Performance} &
    \cell{Poor (ID-heavy)} &
    \cell{Poor (ID-heavy)} &
    \cell{Good (zero-shot)} &
    \cell{Good (inherits coarse semantics)} \tabularnewline

    \cell{Stability} &
    \cell{Medium (sensitive to embedding/index shift)} &
    \cell{Low (ID sparsity)} &
    \cell{Medium (decoding constraints)} &
    \cell{High (semantics-anchored; tiered residual control)} \tabularnewline

    \cell{Predictability} &
    \cell{Medium} &
    \cell{Low} &
    \cell{Low--Medium} &
    \cell{High (tiered control; bounded residual influence)} \tabularnewline

    \cell{Consistency} &
    \cell{N/A} &
    \cell{N/A} &
    \cell{N/A} &
    \cell{Yes (requires tier synchronization)} \tabularnewline

    \bottomrule
  \end{tabular}
\end{table*}

The remainder of the paper is organized as follows. Section \ref{ref: related-work} reviews related work. Section \ref{ref: hsrl} introduces the core components of HSRL: we first describe the semantic hierarchy, and then present the residual learning model architecture designs for coarse-to-fine prediction. We additionally discuss two optimization techniques - (1) tier-aware signal regularization to control the influence of high-variance signals and further improve performance, and (2) semantic clustering for compute/resource sharing (and for enabling higher-capacity modeling in coarse tiers). Section \ref{ref: model-productionization} presents offline and online evaluations of HSRL in Meta Ads retrieval and ranking stack with metrics across model performance (NE, recall), predictability, and stability. Section \ref{ref: future-work} concludes and outlines future directions.

\section{Related Work}\label{ref: related-work}

\textbf{Embedding-based retrieval}. Embedding-based retrieval \cite{huang2020embedding} is a widely adopted solution in modern retrieval systems, typically implemented as a two-tower model (also known as Siamese Networks \cite{bromley1993signature}). The performance of this two-tower framework has also been improved recently with advanced techniques. For example, GTR \cite{ni2022large} shows that scaling up Transformer-based dual encoders yields strong, broadly transferable dense retrievers that generalize well across datasets and tasks with minimal task-specific tuning. ColBERT \cite{khattab2020colbert} preserves token-level embeddings and scores with MaxSim, enabling richer user–item matching. On the efficiency side, approximate nearest neighbor (ANN) search is widely used to accelerate top-$K$ retrieval, e.g., FAISS \cite{douze2025faiss}, a library for efficient similarity search over large-scale embedding vectors that supports ANN indexing methods such as HNSW \cite{malkov2018efficient} and product quantization (PQ) \cite{jegou2010product}.

\textbf{Advanced Model Architectures}. While the two-tower model offers favorable serving efficiency, it has limited expressiveness for modeling user-item or query-item interactions. A line of work proposes more advanced architectures to explicitly capture such interactions. DCN \cite{wang2017deep} learns feature crosses via a cross network, while a parallel deep network captures higher-order nonlinearities. DHEN \cite{zhang2022dhen} is designed to model rich, high-order user/query–item feature interactions by hierarchically combining multiple interaction modules.

\textbf{Hierarchical and Tree-based Retrieval}. Prior work such as Tree-based Deep Model (TDM) \cite{zhu2018learning} and Deep Retrieval (DR) \cite{gao2020deep} proposed hierarchical retrieval frameworks that enable more advanced neural scoring beyond two-tower models. However, these methods often reuse the same model architecture across the tree hierarchy, which can constrain further scaling of model complexity. Moreover, their architectures may still be limited in capturing rich user–item interactions, and may fail to leverage explicit user/query–item interaction features. In addition, they typically rely on iterative procedures (e.g., Expectation–Maximization (EM)) to learn the hierarchy, which can be challenging to optimize and inefficient in practice.

\textbf{Semantic ID Representation}. Many industrial systems historically relied on raw IDs to build representations. With rapid liquidity growth, the field has increasingly shifted toward semantic ID representations. Recent foundation encoders provide stronger semantic embeddings by mapping text \cite{wang2022text} or multi-modal \cite{radford2021learning} content into a shared embedding space that transfers well across tasks and domains. Building on this, some efforts further quantize semantic representations into semantic IDs (\cite{rajput2023recommender}, \cite{singh2024better}), which are more resistant to embedding drift. The work in \cite{zheng2025enhancing} takes a step further by creating semantically meaningful collisions via hierarchical clustering over content embeddings, while also improving storage efficiency. Semantic IDs enable feature aggregation at multiple semantic resolutions, from coarse concepts to fine-grained entities.

\section{Hierarchical Semantic Residual Learning}\label{ref: hsrl}
At a high level, the hierarchical semantic residual learning (HSRL) paradigm is an incremental, residual learning paradigm built on top of a learned semantic hierarchical representation space, and is optimized through tier-aware signal regularization as well as semantic cluster aware compute sharing for improved performance as well as serving efficiency. We now describe each of the components in detail.

\subsection{Semantic Hierarchy}

We begin by defining a \emph{semantic hierarchy}, since a well-structured coarse-to-fine item space is the prerequisite for residual learning and for controlling where model capacity is spent.

Items in recommendation systems can often be characterized along multiple, naturally structured semantic dimensions.  \textbf{Explicit semantic hierarchies} or taxonomies are ubiquitous in real-world recommendation settings. For example, 
\begin{itemize}

  \item \textbf{Commercial products/ads}: \\[-1pt]
\parbox[t]{0.88\linewidth}{\raggedright
  Department $\rightarrow$ Category $\rightarrow$ Subcategory $\rightarrow$ Product Type $\rightarrow$ Material/Color}

  \item \textbf{Organic feeds}\\[-1pt]
\parbox[t]{0.88\linewidth}{\raggedright
  Topic $\rightarrow$ Subtopic $\rightarrow$ Entities $\rightarrow$ Format/Style}
\end{itemize}

Beyond explicit taxonomies, recent approaches (\cite{zheng2025enhancing}) construct \textbf{semantic ID prefixes} by deriving item identifiers from hierarchical clusters learned from semantic similarity induced by item content embeddings from texts, images, or videos.

Once items are mapped into a semantic representation space, they are embedded within a well-defined and more bounded structure. This yields several benefits:

$\bullet$  \emph{Improved scalability and stability}. Many industrial recommenders remain largely ID-based; as the item universe expands, ID cardinality can grow without bound, increasing system complexity and degrading stability and predictability. Semantic representations mitigate these issues by organizing items through shared, reusable semantics, rather than relying on ever-growing unique identifiers.
	
$\bullet$   \emph{Hierarchical decomposition for incremental learning}. Semantic representations can be naturally factorized into a hierarchy of coarse-to-fine components. This structure facilitates incremental learning by enabling updates at appropriate semantic granularity and promoting knowledge transfer to long-tail or newly introduced items. 

\subsection{Residual Learning}

\begin{figure}
    \centering
    \includegraphics[width=1\linewidth]{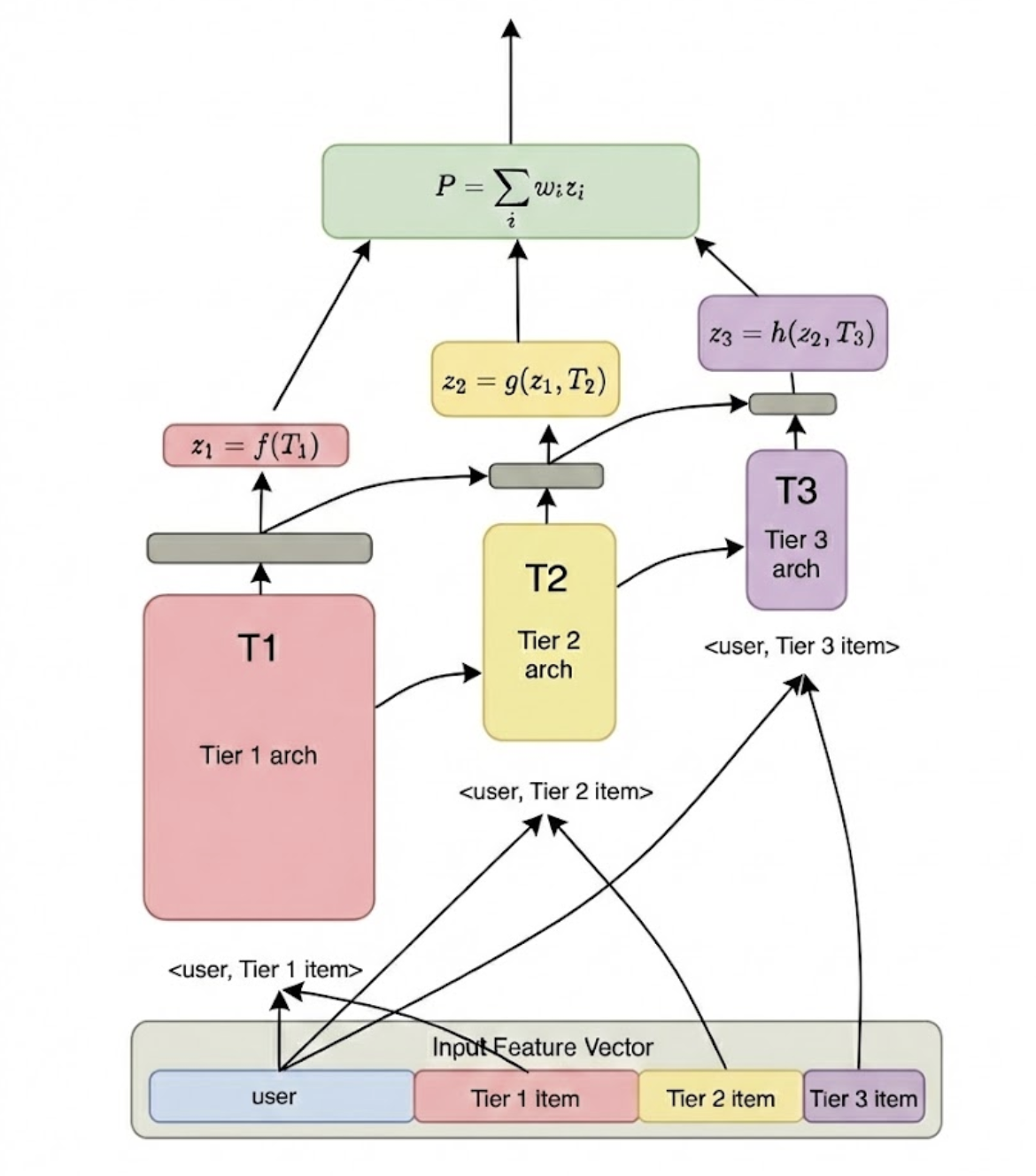}
    \caption{Hierarchical Residual Learning Architecture. \textnormal{Each tier receives the output of the previous tier (or its logits/embeddings) as input, enabling residual learning at each level}.}
        \label{fig:ir}
\end{figure}

Given a semantic hierarchy, we construct a hierarchical incremental learning (coarse-to-fine) architecture, as illustrated in Fig.~\ref{fig:ir}. Conceptually, each tier can be described as below:

\[
\begin{aligned}
z_1 &= f(T_1), \\
z_2 &= g(z_1, T_2), \\
z_3 &= h(z_2, T_3), \\
&\ \ \vdots \\
z_n &= x(z_{n-1}, T_n), \\
P &= \sum_i w_i z_i 
\end{aligned}
\]
where $T_1$, $T_2$, $T_3$, $...$, $T_n$ denote semantic representations from coarse to fine granularity, $f$, $g$ and $h$ denote neural networks for different tiers, $P$ is the final ensembled score from all the tiers. 

In this formulation, the prediction is anchored by the coarse-level component $z_1 = f(T_1)$ and is incrementally refined by the increasingly granular computation of  $z_2 = g(z_1, T_2)$, $z_3 = h(z_2, T_3)$ and so on. Each tier is trained to predict its label while also providing an input to the subsequent tier, encouraging each module to focus on modeling the residual error left by earlier tiers and thereby reducing the capacity required at later stages. As we move to more fine-grained tiers, we incorporate richer item information and obtain progressively more accurate predictions. It is worth noting that the input from tier $i-1$ to tier $i$ need not exactly be the logit output $z_{i-1}$ but can also be some intermediate embeddings. Notationally we still denote it as $z_{i-1}$ for convenience. As a concrete example, $z_1$ can influence $z_2 = g(z_1, T_2)$ either directly as an explicit score input (i.e., $z_1$), or indirectly as a conditional signal through intermediate embeddings.

\subsection{Tier-Aware Signal Regularization}\label{subsec: feature-reg}

We expect both model generalization and delivery predictability to improve after moving to a hierarchical semantic representation space compared to the baseline of learning on a "flat" representation space where all semantic granularities share equal weights. To better align with the incremental learning architecture, we adopt a portfolio of strategies to regulate signal flow and feature usage across tiers.

\paragraph{Restrict exposure of volatile signals}  We restrict the usage of volatile, ephemeral ID–based features within late residual modules and prevent them from influencing coarse tiers, so that they only contribute bounded refinements on top of stable semantic anchors.

\paragraph{Strong regularization} We apply stronger regularization, e.g., feature random dropout, to parameters associated with these features to prevent over-reliance and reduce sensitivity to transient signals.

\paragraph{Hierarchical aggregation} We aggregate features at multi-level semantic levels and feed them into corresponding tiers, improving robustness by pooling evidence across related items and reducing item-level noise.

\subsection{Semantic Clustering}\label{subsec: semantic-clustering}

\begin{figure}
    \centering
    \includegraphics[width=1\linewidth]{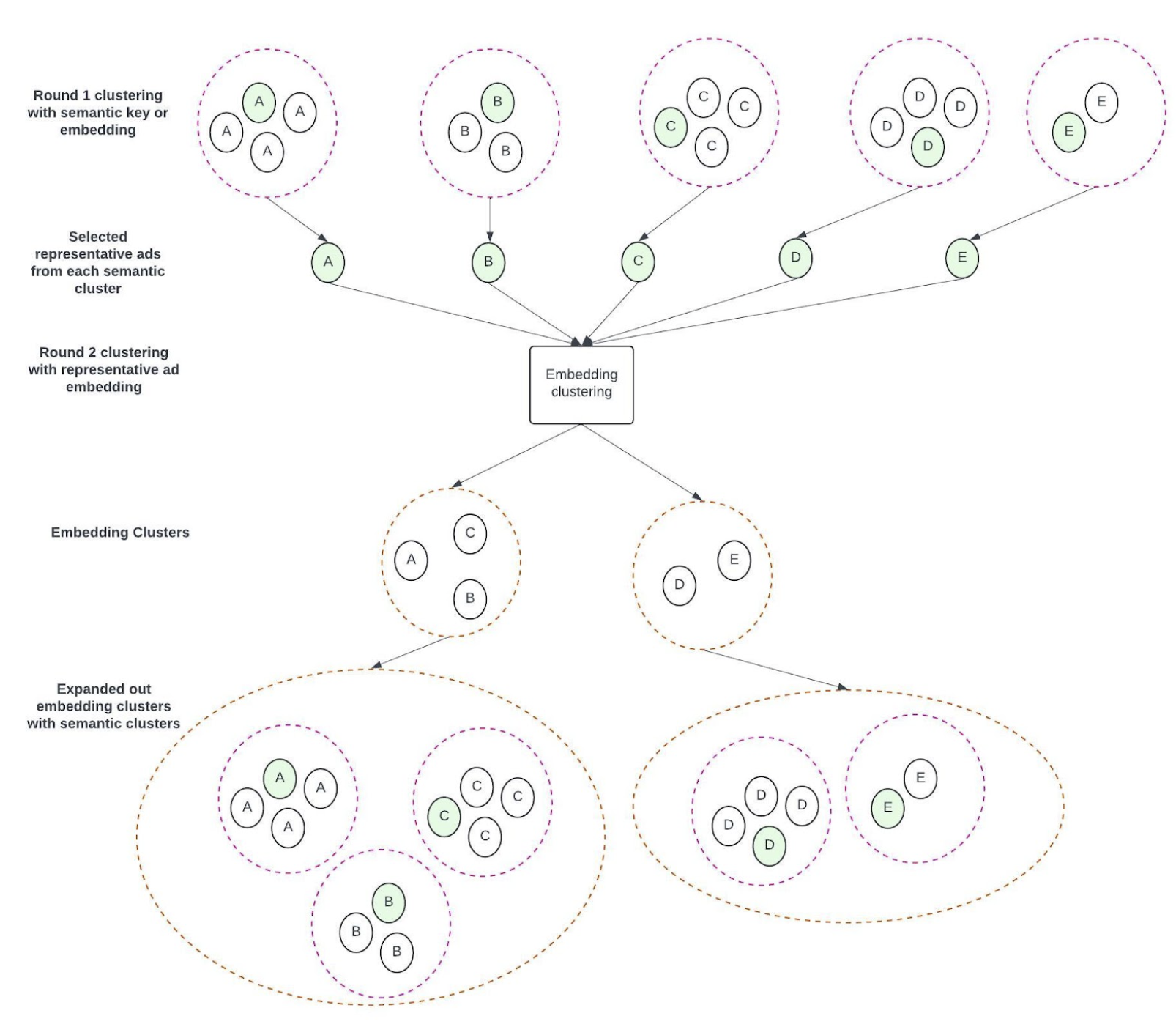}
    \caption{Hybrid Semantic Clustering. \textnormal{Items are first grouped by semantic structure; if the number of semantic clusters exceeds system capacity, an additional learning-based clustering stage is applied over embeddings from each semantic cluster}.}
    \label{fig:clustering}
\end{figure}

Semantic clustering enables compute sharing — at either the embedding level or the prediction level — by grouping semantically similar items and caching computations within each cluster. We adopt a model-based $K$-means clustering \cite{rangadurai2024hierarchical}, which allows explicit control over the number of clusters and is well suited for production deployments where cluster capacity is often constrained. Building on this, we propose a \textbf{hybrid semantic clustering} strategy. We first perform semantic clustering to group items by semantics. If the resulting number of clusters exceeds the capacity budget, we represent each semantic cluster by its semantic embedding and apply learning-based $K$-means over these embeddings to further merge clusters down to a target budget $K$ (Algorithm~\ref{alg:hybrid_clustering}, Fig.~\ref{fig:clustering}).

\begin{algorithm}[tb]
\caption{Hybrid Semantic Clustering with Capacity Constraint}
\label{alg:hybrid_clustering}
\begin{algorithmic}[1]
\Require Item set $\mathcal{I}$;
         semantic clustering  $\textsc{SemanticCluster}(\cdot)$;
         semantic representation $\phi(\cdot)$;
         learning-based $K$-means clustering $\textsc{LearnKMeans}(\cdot, K)$;
         cluster compute budget $K$
\Ensure Final cluster assignment $\mathcal{C}$

\State \textbf{/* Stage 1: Semantic clustering */}
\State $\mathcal{C}_0 \gets \textsc{SemanticCluster}(\mathcal{I})$
\If{$|\mathcal{C}_0| \le K$}
    \State \Return $\mathcal{C}_0$
\EndIf

\State \textbf{/* Stage 2: Budgeted merging over semantic cluster representations */}
\State $\mathbf{Z} \gets \emptyset$ \Comment{Embeddings for semantic-cluster representations}
\ForAll{semantic cluster $c \in \mathcal{C}_0$}    
    \State $\mathbf{z}_c \gets \phi(s_c)$
    \Comment{$s_c$ is shared by all items in $c$ (e.g., semantic ID / token tuple)}
    \State $\mathbf{Z} \gets \mathbf{Z} \cup \{\mathbf{z}_c\}$
\EndFor

\State $\mathcal{M} \gets \textsc{LearnKMeans}(\mathbf{Z}, K)$
\Comment{Merge semantic clusters down to $K$ groups}
\State $\mathcal{C} \gets \textsc{MapBack}(\mathcal{C}_0, \mathcal{M})$
\Comment{Assign each item via its semantic cluster's merged label}
\State \Return $\mathcal{C}$
\end{algorithmic}
\end{algorithm}

\subsection{Key Hypotheses of HSRL}\label{subsec: hsrl-hypotheses}
By design, HSRL aims at tackling the stability and scalability challenges that traditional recommender systems face when the item cardinality grows rapidly, feedback is sparse and non-stationary, and ranking must operate under stringent latency and compute budgets while maintaining predictable delivery. The key hypothesized benefits of HSRL, and how (the mechanism) it addresses these challenges, are discussed as follows.

\paragraph{Scalability via tiered capacity allocation.}
HSRL should scale to growing corpora by assigning high-capacity modeling to coarse semantic tiers while keeping fine-grained refinement lightweight.\\
Mechanism: Expensive computation is performed at low-cardinality semantic tiers (or clusters), and only low-cost residual corrections are applied at finer tiers.

\paragraph{Long-tail generalization under sparse feedback.}
HSRL should improve long-tail behavior by sharing statistical strength among semantically related entities instead of relying on raw-ID supervision alone.\\
Mechanism: Hierarchical semantic representations pool supervision at higher tiers, while residual tiers capture idiosyncratic deviations when sufficient evidence exists.

\paragraph{Predictability through controlled feature influence.}
HSRL can reduce sensitivity and make delivery outcomes more stable under small perturbations by anchoring predictions on coarse semantic tiers and confining volatile signals to controlled refinements.\\
Mechanism: Coarse tiers primarily depend on high-level semantics with lower variance, while tier-aware regularization can limit how short-term raw-ID signals affect late residual tiers.

\paragraph{Elastic compute allocation for ROI-aware ranking.}
HSRL should enable resolution-adaptive evaluation, trading compute for accuracy in a controllable way across stages and demand segments.\\
Mechanism: The system can gate inference depth (e.g., stop at coarse tiers for low-ROI traffic and evaluate residual tiers for high-ROI traffic), achieving cost-aware ranking without sacrificing coverage.

\section{System Integration}\label{ref: model-productionization}

\subsection{Evaluation Metrics}

We use the following portfolio of evaluation metrics for comprehensive understanding of the model's performance, stability and scalability.

\textbf{Performance (NE)}. We use NE to assess offline predictive quality. NE \cite{he2014practical} is the average log loss per impression normalized by the log loss of a constant predictor that outputs the empirical average CTR/CVR from the training set. Lower NE indicates better predictions.

\textbf{Performance (Recall@K)}. Recall@K measures set-level relevance and is widely used for retrieval evaluation. 

\textbf{Predictability (A/A variance)}. We use A/A variance (introduced in \cite{zheng2025enhancing}) to quantify stability and predictability, defined in Algorithm~\ref{alg:aa}. 

\begin{algorithm}[t]
\caption{Computation Methodology for Predictability Metric (A/A Variance)}
\label{alg:aa}
\begin{algorithmic}[1]
\State  Generate a set of identical/similar ad pairs but having different raw item ID;

\State  Extract the associated features;

\State  Evaluate the dataset from \#2 to get the prediction for each example;

\State  Compute the prediction delta for each ad pair in the same user request: $\delta = \frac{|f(a) - f(b)|}{(f(a) + f(b))/2}$ where $a$ and $b$ represent the ads within each pair;

\State  Compute various statistics to compare the prediction delta between models (e.g. compare average, p50, p90 prediction delta, perform paired t-test)
\end{algorithmic}
\end{algorithm}

The \textit{predictability} metric can be mathematically defined as the robustness (or "regularity") of a system's output with respect to "(minor) input or configuration perturbations". The definition of such minor perturbations need to be contextualized with the exact platform and use cases that closely align with advertiser expectation and common practices. With this design principle, we define and construct ad pairs from different channels, based on organic advertiser behaviors, to calculate the A/A variance. Example sources:

$\bullet$ We pick ads that have the same semantics (e.g., ad account, conversion type, optimization goal, app id/pixel id, photo DNA) but slightly different creatives (e.g., different image sizes). These ads have different raw IDs, but we expect them to have similar predictions.

$\bullet$ We pick ads that are identical but have different raw IDs (e.g., ad id) from an internal experimentation framework called Shadow Ads. They should have exactly the same prediction, while their features can be different due to different raw IDs. 

$\bullet$  We even curated minor variants through pixel perturbations or genAI modified creatives to represent variants in the same semantics equivalence class.

$\bullet$ The full spectrum of model stability as a function of input perturbation (as some kind of a Lipschitz regularity property) is an active follow up study of this work.

We proposed and measured A/A variance as a more fundamental indicator of system stability and generalization, which we view as an underlying driver of advertiser-perceived long-tail and cold-start issues. In practice, there is no universally applicable definition of cold start, since expectations and business dynamics vary across advertisers and verticals. That said, we did measure metrics including impression segmented Normalized Entropy (NE), NE on newly-created campaigns, NE on unbiased traffic (random delivery, organic/unattributed data), as well as time-to-stabilize (defined as time since ad creation for the CPA volatility to stabilize below a certain threshold) that we internally use to quantify cold-start, long-tail and generalization.

\textbf{Online topline metric}. We report the online topline metric within Meta Ads system to measure delivered ads value in online A/B experiments. This is also the golden standard to measure the impact in production internally.



\textbf{Scalability (CPU/GPU usage)}. We measure serving efficiency using CPU/GPU usage as an indicator for scalability. Holding model quality constant, lower CPU/GPU cost is preferred, as it frees capacity for other serving components.

\subsection{HSRL Design in Ads Retrieval}
\begin{figure}
    \centering
    \includegraphics[width=1\linewidth]{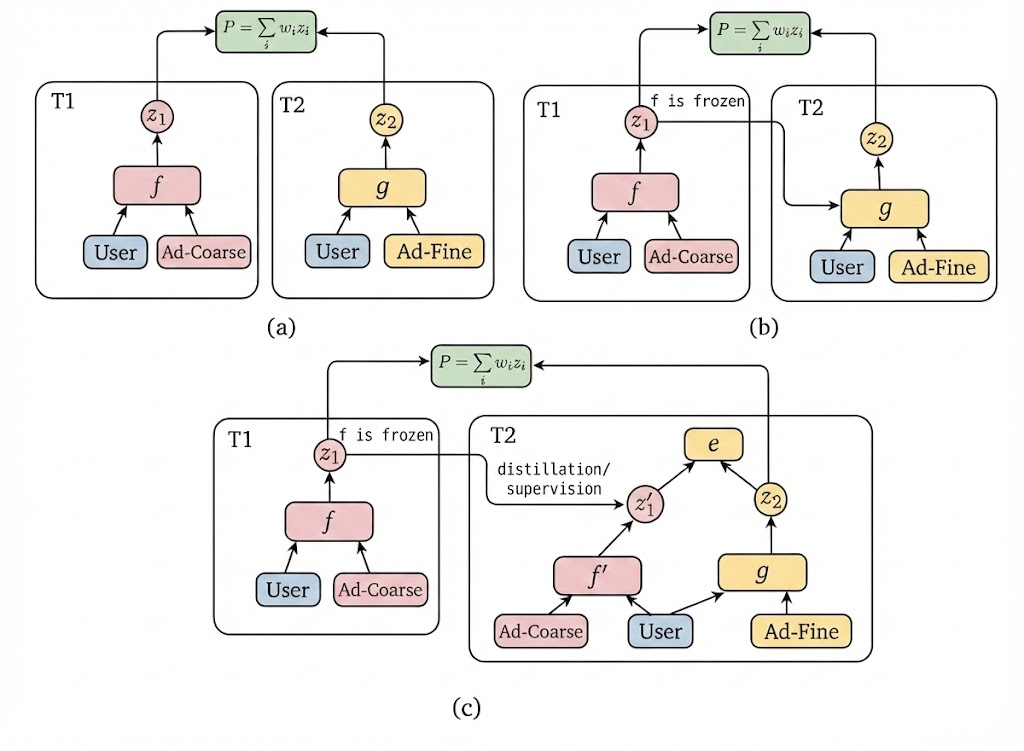}
    \caption{Residual Tier Design.  \textnormal{(a): Simple ensemble, no interaction between tiers; (b): Coarse tier output $z_1=f(T1)$ as direct input to $g(\cdot)$; (c): Auxiliary hierarchical within the residual tier with $f'(\cdot)$ as the distillation of $f$.}}
    \label{fig:sub_ad}
\end{figure}

In the context of ads retrieval, we adopt HSRL with two tiers $T_1$ and $T_2$,  where the ad representation in $T_1$ encodes the intrinsic, long term semantics of the ad and the ad representation in $T_2$ encodes short term strategies such as creative variants. This defines the semantic hierarchy: the coarse tier $T_1$ serves as the stable semantic anchor while $T_2$ models the residual to provide lighter-weight (compared to the coarse tier), more fine-grained adjustments for better differentiation and personalization. With this, we will have a coarse tier model $z_1=f(T_1)$ and a residual model $z_2=g(z_1, T_2)$, and there are several design options to ensemble them (see Figure~\ref{fig:sub_ad}):

1. \textbf{Not using any information from $T_1$}.  In this option, the hierarchical paradigm reduces to multiple independent tiers (Fig.~\ref{fig:sub_ad}a). This is the simplest option for both training and inference. In practice, it typically yields modest gains, mainly due to the implicit regularization effect of an ensemble-like structure.

2. \textbf{Directly reusing $z_1=f(T_1)$ as input to $g(\cdot)$}. Here, the output of the coarse tier is injected into the residual model and co-trained with $T_2$. There are multiple choices for where and how to inject this signal. For example, one can use the coarse score as an input feature to $g(\cdot)$ (Fig.~\ref{fig:sub_ad}b), or reuse intermediate representations such as the embeddings from the last few layers of $f(T_1)$.

3. \textbf{An auxiliary hierarchical module within the residual tier (proposed)}. As shown in Fig.~\ref{fig:sub_ad}c, we propose a lightweight $T_1$ module, denoted as $f'(T_1)$, within the residual tier, alongside the $T_2$ module $g(T_2)$. To stay consistent with the coarse-tier predictor, we \emph{distill} the coarse-tier output $z_1=f(T_1)$ (which can be a logit, probability, or embedding) into $f'(T_1)$. We then introduce an interaction module $e$ between $f'(T_1)$ and $g(T_2)$, so that $g(T_2)$ learns residual refinements conditioned on $f'(T_1)$, which can be viewed as a proxy of $f(T_1)$. To further optimize model stability and preserve the residual interpretation, we apply explicit supervision only to the $f'(T_1)$ (via distillation from $z_1$) and to the interaction output of $e$ (via the main task loss); the $g(T_2)$ parameters are updated through gradients flowing from $e$, without being directly supervised.

\subsection{Offline and Online Experiments}
\label{benchmark}
We conducted extensive offline ablation studies to evaluate the contributions of different components in HSRL.

As we mentioned previously, our intent is to evaluate HSRL against strongest production-relevant baseline. To isolate the value of HSRL’s key design choices (semantic split, direct cross-tier coupling, auxiliary residual design, signal regulation, and clustering), we keep the overall setup matched to the baseline and avoid introducing additional tuning variables. For this reason, the paper emphasizes the design differences most relevant to HSRL rather than exhaustively reporting all shared setup details and parameters.

Despite the surge of various new frameworks, two-tower paradigm still dominates the retrieval stage of recommender systems. \underline{Our baseline} is an \emph{ensemble} of a two-tower decoupled sparse neural networks (\textbf{DSNN}) which is a two-tower model with rich user–item interactions, with a lightweight variant that retains the DSNN structure but uses simplified interaction modules (\textbf{SlimDSNN}). As discussed in the introduction, DSNN-style architectures can achieve strong accuracy, but are typically too costly to run directly at retrieval time. In practice, they are often served with cluster-based compute sharing to amortize the inference cost. The trade-off is then cluster-level predictions can introduce bias and degrade item-level prediction fidelity. Therefore DSNN is commonly ensembled with a more lightweight model (e.g., SlimDSNN) to balance this trade-off.

\underline{Our HSRL testing model architecture} uses DSNN as the coarse-tier foundation with higher model capacity, and SlimDSNN as the residual tier model architecture. This capacity allocation also matches the principle of incremental modeling: a higher capacity coarse model captures stable, high-level signal, while a lighter residual model refines the predictions with controlled additional complexity. 

First we look at the model prediction \textbf{NE} and \textbf{recall} metrics. Table \ref{tab:ensemble} presents the offline experiment results compared against the set baseline. We start with equal weights $w_1=w_2=0.5$ for the $T_1$-$T_2$ ensemble. Notationally, we use arrows $\uparrow$ or $\downarrow$ to indicate the ideal direction of metric movement.

\begin{table}[tb]
\centering
\caption{Offline Performance with Various Residual Model Design}
\label{tab:ensemble}

\small
\renewcommand{\arraystretch}{1.6}

\begin{minipage}{0.88\columnwidth}
\centering
\setlength{\tabcolsep}{3pt}

\begin{tabular*}{\linewidth}{@{}l@{\extracolsep{\fill}}ll@{}}
\hline
\parbox[c]{0.45\linewidth}{\raggedright\textbf{Model}} &
\parbox[c]{0.15\linewidth}{\raggedright\textbf{NE $\Delta$} ($\downarrow$)} & 
\parbox[c]{0.18\linewidth}{\raggedright\textbf{Recall $\Delta$} ($\uparrow$)} \\
\hline

\parbox[c]{0.45\linewidth}{\raggedright Baseline} &
\parbox[c]{0.15\linewidth}{\raggedright --} &
\parbox[c]{0.18\linewidth}{\raggedright --} \\[0.1in]

\parbox[c]{0.45\linewidth}{\raggedright Simple ensemble \(0.5 f(T_1) + 0.5 g(T_2)\) -- Fig.~\ref{fig:sub_ad}a} &
\parbox[c]{0.15\linewidth}{\raggedright +0.01\%} &
\parbox[c]{0.18\linewidth}{\raggedright +0.34\%} \\[0.1in]

\parbox[c]{0.45\linewidth}{\raggedright Coarse-tier output \(f(T_1)\) as direct input to \(g(\cdot)\) -- Fig.~\ref{fig:sub_ad}b} &
\parbox[c]{0.15\linewidth}{\raggedright -0.01\%} &
\parbox[c]{0.18\linewidth}{\raggedright +0.10\%} \\[0.1in]

\parbox[c]{0.45\linewidth}{\raggedright Auxiliary hierarchical within the residual tier -- Fig.~\ref{fig:sub_ad}c} &
\parbox[c]{0.15\linewidth}{\raggedright -0.11\%} &
\parbox[c]{0.18\linewidth}{\raggedright +0.19\%} \\[3.5pt]

\hline
\end{tabular*}

\vspace{3pt}

\parbox{\linewidth}{%
\footnotesize\itshape\raggedright
NE gains above 0.05\% are generally considered statistically significant ~\cite{rangadurai2024hierarchical}.
}%
\end{minipage}
\end{table}

Key learning from offline evaluations:

$\bullet$  \textbf{A simple ensemble between coarse and residual tiers (Fig.~\ref{fig:sub_ad}a) improves recall but yields roughly neutral NE}. This suggests that a semantic split alone can provide a lightweight gain (e.g., better coverage/recall), but without an explicit residual mechanism the improvement is not strong enough to translate into meaningful prediction accuracy (NE) gains.

$\bullet$  \textbf{Feeding $f(T_1)$ directly into $g(\cdot)$ (Fig.~\ref{fig:sub_ad}b) yields unsatisfactory overall performance (worse recall, marginally better NE) relative to the simple ensemble}. A plausible training-time mechanism is that feeding $f(T_1)$ directly into $g$ may induce stronger co-adaptation through gradient domination, making the residual branch less complementary to the coarse branch.


 $\bullet$  \textbf{The auxiliary hierarchical variant (Fig.~\ref{fig:sub_ad}c) achieves the best overall performance of NE and recall.} This is aligned with the value proposition from HSRL that the auxiliary structure encourages $g(\cdot)$ to model a true residual on top of $f(T_1)$, rather than redundantly relearning coarse-tier signal.

We further tune the residual model (Table~\ref{tab:ne_variants}) to better understand the design. (i) More expressive interaction architectures do not necessarily improve the final ensemble unless they are compatible with its aggregation form. Since the predictor combines tiers through a simple weighted sum to preserve predictability, additional non-linear coupling between the coarse and residual tiers yields limited benefit and can hurt predictability. (ii) Removing the supervision from $f(T_1)$ substantially degrades both the ensemble task $e$ and the final ensemble. This is expected because $f'(T_1)$ is lightweight; without supervision from the main coarse semantic model, it cannot reliably track the coarse-tier signal, and the ensemble loses the benefit of alignment across tiers.



\begin{table}[tb]
\centering
\caption{Additional Ablations on the Residual Model}
\label{tab:ne_variants}
\setlength{\tabcolsep}{3pt}
\small
\renewcommand{\arraystretch}{1.6}

\begin{tabular}{lll}
\hline
\parbox[c]{0.45\columnwidth}{\raggedright\textbf{Variant}} &
\parbox[c]{0.18\columnwidth}{\raggedright\textbf{NE $\Delta$ of task $e$}} &
\parbox[c]{0.18\columnwidth}{\raggedright\textbf{Ensemble NE $\Delta$} ($\downarrow$)} \\ [3pt]
\hline
\parbox[c]{0.45\columnwidth}{\raggedright Auxiliary hierarchical within residual tier} &
\parbox[c]{0.20\columnwidth}{\raggedright --} &
\parbox[c]{0.18\columnwidth}{\raggedright --} \\ [3pt]

\parbox[c]{0.45\columnwidth}{\raggedright More complex interaction arch $e$} &
\parbox[c]{0.20\columnwidth}{\raggedright -0.13\%} &
\parbox[c]{0.18\columnwidth}{\raggedright +0.12\%} \\ [3pt]


\parbox[c]{0.45\columnwidth}{\raggedright No supervision from $f(T_1)$ for $f'(T_1)$} &
\parbox[c]{0.20\columnwidth}{\raggedright 1.05\%} &
\parbox[c]{0.18\columnwidth}{\raggedright 0.24\%} \\[3pt]
\hline
\end{tabular}
\end{table}




In addition to model NE and recall, we evaluate model stability and predictability defined by the \textbf{A/A variance} metric (Algorithm \ref{alg:aa}) with different ensemble weights between coarse tier and residual tier. As shown in Table~\ref{tab:aa_weight}, introducing semantic hierarchy in the coarse+residual ensemble consistently reduces A/A variance, and shifting more weight to the coarse tier further amplifies the reduction. This is consistent with HSRL’s design in which the coarse-fine tiered framework should help with stability and predictability. For the best setup w/ $w_1=w_2=0.5$, we observed stat-sig 0.48\% NE improvement on unbiased traffic (created through random delivery); and we observed stat-sig 3.15\% reduction of time-to-stabilize for newly-created ads in the online experiment.




\begin{table}[tb]
\centering
\caption{A/A Variance under Various Ensemble Weights}
\label{tab:aa_weight}
\setlength{\tabcolsep}{3pt}
\small
\renewcommand{\arraystretch}{1.15}

\begin{tabular}{lll}
\hline
\parbox[c]{0.45\columnwidth}{\raggedright\textbf{Variant}} &
\parbox[c]{0.20\columnwidth}{\raggedright\textbf{A/A Var $\Delta$} ($\downarrow$)}  \\
\hline

\multicolumn{3}{l}{\parbox[c]{0.70\columnwidth}{\raggedright\textbf{\(w_1=0.9,\, w_2=0.1\)}}} \\
\parbox[c]{0.45\columnwidth}{\raggedright Baseline ensemble} &
\parbox[c]{0.20\columnwidth}{\raggedright --} \\
\parbox[c]{0.45\columnwidth}{\raggedright Coarse + residual ensemble} &
\parbox[c]{0.20\columnwidth}{\raggedright -15.59\%} \\[2pt]

\hline
\multicolumn{3}{l}{\parbox[c]{0.70\columnwidth}{\raggedright\textbf{\(w_1=0.5,\, w_2=0.5\)}}} \\
\parbox[c]{0.45\columnwidth}{\raggedright Baseline ensemble} &
\parbox[c]{0.20\columnwidth}{\raggedright --} \\
\parbox[c]{0.45\columnwidth}{\raggedright Coarse + residual ensemble} &
\parbox[c]{0.20\columnwidth}{\raggedright -6.30\%} \\[2pt]

\hline
\multicolumn{3}{l}{\parbox[c]{0.70\columnwidth}{\raggedright\textbf{\(w_1=0.1,\, w_2=0.9\)}}} \\
\parbox[c]{0.45\columnwidth}{\raggedright Baseline ensemble} &
\parbox[c]{0.20\columnwidth}{\raggedright --} \\
\parbox[c]{0.45\columnwidth}{\raggedright Coarse + residual ensemble} &
\parbox[c]{0.20\columnwidth}{\raggedright -2.84\%} \\[3pt]

\hline
\end{tabular}
\end{table}

We then experiment with tier-aware representation design to see the effects of signal regulation/separation, which is introduced in Subsection~\ref{subsec: feature-reg}. From our experiments (results in Table~\ref{tab:feature}), we found that adding $T_2$-level (Ad-Fine) features to residual $g$ can improve both the residual NE and the overall ensemble NE, whereas injecting $T_1$-level (Ad-Coarse) features into $g$ regresses the ensemble gains. The former reduces tier-level bias 
while the latter increased cross-tier dependence and weakened tier complementarity. This is consistent with our hypothesis of the regularization effect of tier-aware signal regulation.

\begin{table}[!htb]
\centering
\caption{Tier-Aware Signal Regulation for Residual Model}
\label{tab:feature}
\setlength{\tabcolsep}{3pt}
\small
\renewcommand{\arraystretch}{1.6} 

\begin{tabular}{lll}
\hline
\parbox[c]{0.4\columnwidth}{\raggedright\textbf{Variant}} &
\parbox[c]{0.25\columnwidth}{\raggedright\textbf{Residual Model NE $\Delta$} ($\downarrow$)} &
\parbox[c]{0.27\columnwidth}{\raggedright\textbf{Ensemble NE $\Delta$} ($\downarrow$)} \\ 
\hline
\parbox[c]{0.40\columnwidth}{\raggedright Auxiliary hierarchical within the residual tier} &
\parbox[c]{0.25\columnwidth}{\raggedright -} &
\parbox[c]{0.27\columnwidth}{\raggedright -} \\ 
\parbox[c]{0.40\columnwidth}{\raggedright Add Ad-Fine features to $g(\cdot)$} &
\parbox[c]{0.25\columnwidth}{\raggedright -0.07\%} &
\parbox[c]{0.27\columnwidth}{\raggedright -0.05\%} \\
\parbox[c]{0.40\columnwidth}{\raggedright Add Ad-Fine + Ad-Coarse features to $g(\cdot)$} &
\parbox[c]{0.25\columnwidth}{\raggedright -0.11\%} &
\parbox[c]{0.27\columnwidth}{\raggedright 0.03\%} \\[3pt]
\hline
\end{tabular}
\end{table}

Overall, the offline evaluations validate the core advantages of HSRL (Subsection~\ref{subsec: hsrl-hypotheses}). We further tested the HSRL architecture (DSNN-GPU + SlimDSNN-CPU) in the Ads retrieval stack through a series of online experiments, and observed improvements consistent with the offline results. We use \textit{pretest} to evaluate a candidate configuration against the current production baseline, and \textit{backtest} to evaluate a deployed configuration against the previous baseline. In particular, HSRL achieved statistically significant \textbf{0.33\% online topline metric lift} in pretest, and statistically significant \textbf{0.4\%} lift in backtest.

As discussed in our key hypotheses, scalability in HSRL is achieved through tiered capacity allocation, where expensive computation is concentrated on coarse semantic tiers and can be amortized through clustering. In practice, this introduces a quality-efficiency trade-off: increasing the cardinality of the coarse semantic tiers can save capacity, but may also compromise prediction quality. A full characterization of this trade-off as corpus size grows is beyond the scope of this paper. Instead, we provided infra-constant comparisons between semantic/hybrid clustering (Subsection~\ref{subsec: semantic-clustering}) and the learning-based clustering baseline.

In our online experiments, we adopt the same fixed cluster compute budget as the default learning-based clustering system ($K=5000$), ensuring a fair comparison and isolating the effect of the proposed framework from that of changing the cluster compute budget itself. Under this matched-budget setting, hybrid clustering achieves performance comparable to purely learning-based clustering. Since clustering is precomputed from ad-level information, it incurs no online construction cost. In online experiments, hybrid clustering reduces the number of clusters by 24\%, translating to a \textbf{14\% GPU reduction} while maintaining neutral serving latency (0.00\%). Compared with learning-based clustering, which is agnostic to semantic structure and may separate semantically similar items into different clusters, the semantic/hybrid approach better preserves higher-level semantic structure while satisfying practical online serving cluster-capacity constraints.

We validate HSRL through controlled offline and online experiments. Due to confidentiality constraints, we report only aggregated relative improvements (e.g., NE$\Delta$, Recall$\Delta$, A/A variance$\Delta$, and online topline metric$\Delta$), and omit product-specific details such as traffic volume and advertiser-identifying breakdowns.

\subsection{HSRL Beyond Retrieval}


The retrieval results above do not restrict HSRL to retrieval-only settings. To illustrate its applicability beyond retrieval, we briefly describe a ranking-stage instantiation below.

\subsubsection{Creative Ranker: Applying HSRL in Ranking}

 A surge in creative content is one of the main drivers of ads inventory growth, including GenAI creatives, flexible formats, and creative relaxation. However, the ads delivery stack is already operating near capacity and cannot efficiently process this additional load. Existing solutions typically rely on non-personalized ad dropping and lightweight models, which can prematurely discard promising ads and incentivize advertisers to create overly fragmented campaigns. 
 
 To address this issue, the team developed Incremental Resolution (IR), a framework that (1) processes more ads by treating a group of creatives as a single coarse semantic unit in earlier stages, and (2) introduces dedicated later-stage ranking to model fine-grained differences across creatives. This design naturally aligns with HSRL: early stages provide the coarse semantic anchor, while a later-stage model refines the prediction through creative-level residual signals. 
 
 Concretely, we built a dedicated DSNN-based Creative Ranker (CR) at the first ranking stage. The CR problem differs from standard ads ranking. In standard ads ranking, the objective is to produce accurate pointwise estimates for each user--ad pair. In contrast, CR focuses on selecting the best creative for a given user and ad. Since the paced bid is shared across creatives within the same campaign and selection is made within a creative group, this setting also admits alternative supervision strategies such as pairwise or ranking-based losses. Among the variants we evaluated, the Creative Ranker that adopts the residual design of HSRL achieved the best performance, delivering a statistically significant \textbf{0.16\% global online topline metric lift} during online testing. Introducing this additional model increased global CPU usage by 0.443\%, which is expected due to the extra model inference and ad-unit preparation cost, while overall serving latency remained neutral.

\section{Concluding Remarks}\label{ref: future-work}

In this paper, we introduced HSRL, a general framework that combines \emph{hierarchical semantic representations} with \emph{residual learning}. Across extensive offline and online experiments, as well as multiple ranking and retrieval use cases, we showed that HSRL can effectively address the stability–personalization trade-off in large-scale ads retrieval by anchoring predictions to stable coarse semantics while preserving fine-grained personalization through residual signals. Empirically, HSRL delivers consistent gains in model quality, stability, predictability, and serving efficiency under fixed infra constraints.

The contribution of this work lies in the HSRL framework as a whole, with the primary methodological novelty being the hierarchical residual formulation together with tier-aware signal control. In particular, HSRL uses a coarse semantic tier as a stable anchor and a fine tier for controlled residual refinement, while preserving cross-tier complementarity through the proposed residual design. Other elements, such as semantic hierarchy construction and clustering, mainly play enabling roles that make the framework practical and efficient in online settings.

At the same time, HSRL contains several interacting components, and a fully exhaustive sensitivity analysis over all possible design choices and hyperparameter combinations is beyond the scope of this paper. Instead, our goal is to validate the overall framework and isolate its primary design choices under fixed infra constraints. Nevertheless, the study yields several informative component-level observations. 

$\bullet$ Because model capacity is matched to the default system baseline, the reported 14\% efficiency gain can be largely attributed to the hybrid clustering design. 

$\bullet$ Since hybrid clustering achieves performance comparable to purely learning-based clustering, the model-quality gains are primarily driven by the hierarchical residual design rather than clustering alone. 

$\bullet$ The semantic hierarchy used in this paper is intentionally simple and business-aligned, rather than exhaustively optimized.We have also explored semantic-ID-based hierarchy construction as an alternative representation space, which may enable more systematic sensitivity analysis over hierarchy depth and granularity, but this remains ongoing work due to the additional feature-building effort required. Looking ahead, an important direction is to make the model adaptively determine when to rely on stable coarse semantic signals versus when to exploit fine-grained signals, depending on the prediction task, user, and context. One promising direction is to learn a density function over hierarchical semantic tiers and combine it with a mixture-of-experts architecture to dynamically allocate capacity and regulate signal utilization across tiers.

\bibliographystyle{ACM-Reference-Format}
\bibliography{sample-base}

\end{document}